%% file: example_paper.tex
\documentclass{article}

\usepackage{microtype}
\usepackage{graphicx}
\usepackage{subcaption}
\usepackage{booktabs}
\usepackage{colortbl}
\definecolor{rowgray}{gray}{0.92}
\usepackage{xspace}
\usepackage{multirow}
\newcommand{\ours}{DexTacMimic\xspace}

\usepackage{hyperref}

\usepackage[preprint]{icml2027}

\usepackage{amsmath}
\usepackage{amssymb}
\usepackage{mathtools}
\usepackage{amsthm}

\usepackage[capitalize,noabbrev]{cleveref}
\crefname{figure}{Fig.}{Figs.}
\Crefname{figure}{Fig.}{Figs.}
\crefname{equation}{Eq.}{Eqs.}
\Crefname{equation}{Eq.}{Eqs.}

\theoremstyle{plain}

\theoremstyle{definition}

\theoremstyle{remark}

\usepackage[textsize=tiny]{todonotes}

\icmltitlerunning{\ours{}: Toward Long-Horizon Dexterous Manipulation}

\begin{document}

\twocolumn[
  \icmltitle{\ours{}: Toward Long-Horizon Dexterous Manipulation via \\ Touch World Modeling}
  
  \icmlsetsymbol{equal}{*}
  \icmlsetsymbol{corr}{$\dagger$}
  \icmlsetsymbol{lead}{$\ddagger$}
  
  \begin{icmlauthorlist}
    \icmlauthor{Yibiao Hu}{xidian}
    \icmlauthor{Haoyu Zhao}{nus,lead}
    \icmlauthor{Xudong Wang}{nus}
    \icmlauthor{Weiguang Zhao}{nus}
    \icmlauthor{Xun Xu}{astar}
    \icmlauthor{Ziyi Ye}{fudan} \\
    \icmlauthor{Hong Han}{xidian}
    \icmlauthor{Zuxuan Wu}{fudan}
    \icmlauthor{Shuicheng Yan}{nus,corr}
  \end{icmlauthorlist}
  \vskip 0.06in
  {\centering\normalsize $^{1}$Xidian University \quad $^{2}$National University of Singapore \quad $^{3}$IAIC, A*STAR \quad $^{4}$Fudan University\par}
  \vskip 0.06in

  \icmlaffiliation{xidian}{Xidian University, Xi'an, China}
  \icmlaffiliation{nus}{National University of Singapore, Singapore}
  \icmlaffiliation{fudan}{Fudan University, Shanghai, China}
  \icmlaffiliation{astar}{IAIC, A*STAR, Singapore}

  \icmlcorrespondingauthor{Shuicheng Yan}{yansc@nus.edu.sg}

  \icmlkeywords{Dexterous Manipulation, Visuo-Tactile Learning, Differentiable World Models, Hierarchical Policies, Imitation Learning}

  \vskip 0.12in
  {\begin{center}
    \includegraphics[width=\textwidth]{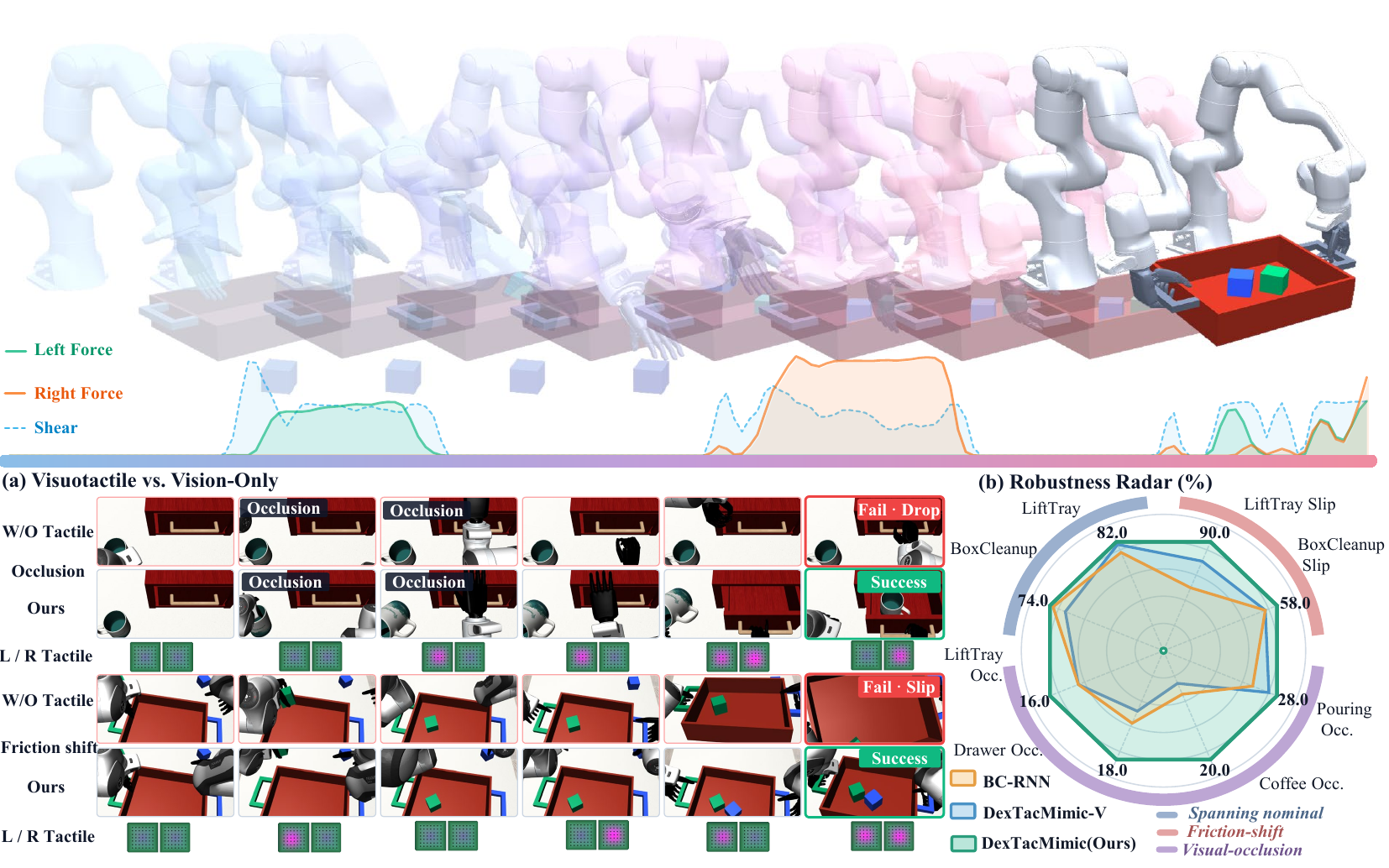}
    \vskip -0.05in
    \captionof{figure}{\textbf{Long-horizon dexterous manipulation with \ours{}.} Top: time-lapse of a LiftTray rollout, aligned with left-hand force, right-hand force, and shear. (a) Rollouts without touch and with \ours{} on DrawerCleanup under visual occlusion and on LiftTray under friction shift, with left and right tactile maps below our frames. (b) Success rates (\%) of BC-RNN, the vision-only ablation \ours{}-V, and \ours{} on eight task settings spanning nominal, friction-shift, and visual-occlusion setting}
    \label{fig:teaser}
  \end{center}}
  \vskip 0.2in

]

\printAffiliationsAndNotice{%
  \textsuperscript{$\ddagger$}Project Lead.
  \textsuperscript{$\dagger$}Corresponding Author.
}

\input{sections/abstract}

\input{sections/introduction}

\input{sections/related_work}

\input{sections/method}

\input{sections/experiments}

\input{sections/conclusion}

\bibliography{example_paper}
\bibliographystyle{icml2027}

\end{document}

%% file: sections/abstract.tex
\begin{abstract}
Visuomotor imitation policies learn complex manipulation skills from demonstrations, yet they must infer grasp stability from images and proprioception. When the fingers obscure the object, a policy may miss the onset of slip and continue to the next stage after losing its grasp. Changes in fingertip forces can reveal slip before the object visibly moves, giving the hand time to respond. We present \ours{}, a visuotactile framework for long-horizon bimanual dexterous manipulation that uses touch to correct grasps and track task progress. The Visuotactile Action Policy adjusts wrist and finger commands at every control step using normal and shear forces at the palms and fingertips. To carry contact information across stages, a Hierarchical Touch World Model learns how actions change tactile readings, proprioception, and visual features. Its upper levels estimate grasp stability and task progress from contact history and predict the next subgoal. On LiftTray under reduced friction, \ours{} raises task success by 16 percentage points over its vision-only counterpart. Across six DexMimicGen tasks under nominal conditions, reduced friction, and visual occlusion, \ours{} outperforms recurrent behavioral cloning on average (55.0\% versus 51.9\%). With synthetic occlusions added during training, overall success rises to 64.7\% versus 59.7\% for the augmented baseline.
\href{https://hybdxxw.github.io/DexTacMimic/}{hybdxxw.github.io/DexTacMimic}.
\end{abstract}

%% file: sections/introduction.tex
\section{Introduction}
\label{sec:intro}

Consider a robot that places two blocks into a tray and then lifts the tray with both hands, as illustrated in \cref{fig:teaser}. When friction drops or a grasp becomes unbalanced, touch at the fingertips and palm detects incipient slip immediately, whereas a camera reveals the failure only after the block has visibly shifted. Without rapid tactile stabilization, the hand fails to recover the grasp in time and advances to lift an incomplete tray. In long-horizon dexterous manipulation, the cost of delayed feedback is therefore not a single inaccurate motion, but hundreds of subsequent steps executed from the wrong task state.

Visuomotor imitation learning has made multi-stage manipulation increasingly tractable. Recurrent behavioral cloning~\citep{mandlekar2022robomimic}, action chunking~\citep{zhao2023act}, and diffusion policies~\citep{chi2023diffusion} learn accurate behaviors from demonstrations, and DexMimicGen~\citep{jiang2025dexmimicgen} scales data generation to bimanual dexterous hands. Because these policies rely solely on vision and proprioception, they must infer contact from its visible consequences. Visuotactile policies remove this latency through direct contact sensing, enabling faster grasp stabilization and higher accuracy in contact-rich skills~\citep{huang20243dvitac,xue2025rdp,he2025foar}. Fast local feedback alone, however, corrects only the current motion. A contact event unfolds over a few control steps, whereas the task stage it governs persists for hundreds.

Connecting immediate tactile reaction with long-horizon planning requires modeling how actions alter contact. Differentiable world models provide a compelling starting point. SuperMimic~\citep{liao2026supermimic} scales humanoid whole-body control with a single shared dynamics model, and Dexify~\citep{wang2026dexify} and Toccata~\citep{zang2026toccata} extend this idea to dexterous hand-object interaction. Yet these approaches focus on reference-motion tracking and depend on privileged object poses unavailable to pixel-based policies. TacMimic~\citep{liu2026tacmimic} incorporates contact forces into the world model and critic, but omits touch from the test-time policy, so contact shapes training rather than online reaction during execution.

We introduce \ours{}, a visuotactile framework for long-horizon bimanual dexterous manipulation that decouples hierarchical contact world modeling from closed-loop action execution, as shown in \cref{fig:method}. Its first component is a three-level Hierarchical Touch World Model (TWM) operating purely in visuotactile sensor space. At the step level, the world model learns how actions modify contact by predicting next-step proprioception, visual features, and 12-pad normal and shear forces across the palms and fingertips. Stacked above it with progressively slower memory decay, a phase-level state estimator reconstructs occlusion-aware visual beliefs while tracking task stage, grasp retention, and incipient slip, and a task-level predictor anticipates cross-phase subgoals across stage boundaries. Its second component is a unified Visuotactile Action Policy that combines live visual features, falling back to the reconstructed visual belief during camera occlusion, with proprioception and touch at every step. Modulated by this multi-scale context, the policy reacts immediately to stabilize slippery or occluded grasps while keeping downstream stages consistent with physical contact outcomes. Unlike Reactive Diffusion Policy~\citep{xue2025rdp}, which uses fast tactile feedback only to refine local action chunks, \ours{} also carries contact state forward across task stages.

Adding sparse touch and auxiliary predictive losses to visuomotor imitation risks overfitting free-space correlations and destabilizing visual feature learning. We address both issues by filtering 12-pad touch through a context-dependent gate initialized near closed and separating the two branches with bidirectional stop-gradient boundaries. The hierarchical world model reads stop-gradient-isolated visual features so auxiliary predictive losses never perturb visual encoding, while action gradients update only the visuotactile encoder and policy. Detached hierarchical context modulates the policy from an identity initialization via zero-initialized residual feature-wise modulation, ensuring that optimization starts from a clean visuomotor baseline. At inference, \ours{} relies solely on multi-view RGB, proprioception, 12-pad touch, and a camera visibility signal, with zero object poses or meshes.

Across six multi-stage DexMimicGen tasks spanning nominal execution, friction shift, and visual occlusion, \ours{} achieves a zero-shot overall success rate of 55.0\% compared with 51.9\% for a recurrent behavioral cloning baseline, with larger advantages under friction shift and visual occlusion. Activating visual-belief reconstruction through occlusion-augmented training further raises occlusion success to 51.0\% and overall success to 64.7\% compared with 59.7\% for the baseline. Tactile zeroing and cyclic finger permutation degrade performance across all three settings, and paired trajectory analyses show that immediate shear and bilateral contact feedback stabilizes grasps earlier and prevents blind stage progression. Our contributions are summarized below.

\begin{itemize}
  \item  We present \ours{}, separating hierarchical contact world modeling from closed-loop execution via bidirectional stop-gradient isolation, context-gated touch fusion, and identity-initialized residual modulation without privileged object poses.
  \item  We design a hierarchical touch world model that learns action-conditioned step-level contact and slip dynamics and abstracts them into phase-level visual belief and stability estimation and cross-phase subgoal prediction.
  \item Across six bimanual dexterous tasks under nominal, friction-shift, and visual-occlusion settings, \ours{} achieves a 6\% relative improvement zero-shot and an 8.4\% relative gain under occlusion-augmented training, supported by tactile negative controls and qualitative rollout analyses.
\end{itemize}

%% file: sections/related_work.tex
\section{Related Work}
\label{sec:related}

\paragraph{Bimanual Dexterous Imitation Learning.}
Early in-hand dexterous controllers relied on reinforcement learning with privileged state access~\citep{andrychowicz2020learning}. Visuomotor imitation instead learns directly from demonstrations using recurrent behavioral cloning with Spatial Softmax~\citep{finn2016spatial,mandlekar2022robomimic}, action-chunking transformers~\citep{zhao2023act}, or conditional diffusion policies~\citep{chi2023diffusion}. MimicGen~\citep{mandlekar2023mimicgen} and DexMimicGen~\citep{jiang2025dexmimicgen} reduce teleoperation cost by synthesizing multi-stage demonstrations across randomized object layouts. Because these policies infer contact solely through images and proprioception, they remain vulnerable to unmodeled slip and camera occlusion, whereas \ours{} integrates distributed touch across both step-level control and multi-stage reasoning.

\paragraph{Visuotactile Manipulation Policies.}
3D-ViTac~\citep{huang20243dvitac} fuses 3D point clouds with dense tactile arrays for fine-grained bimanual manipulation. Reactive Diffusion Policy~\citep{xue2025rdp} refines low-frequency visual action chunks using high-frequency tactile feedback, and FoAR~\citep{he2025foar} pairs force sensing with short-horizon contact prediction. These approaches employ touch primarily for local reactive correction. \ours{} additionally lifts contact representations into slower recurrent layers that maintain occlusion-aware beliefs, track task stages and slip, and predict cross-phase subgoals.

\paragraph{World Models and Hierarchical Control.}
Differentiable world models accelerate physics-based control by propagating analytic gradients through contact transitions. SuperMimic~\citep{liao2026supermimic} scales whole-body humanoid tracking with a single shared model, while Dexify~\citep{wang2026dexify} and Toccata~\citep{zang2026toccata} address dexterous hand-object retargeting and tracking. TacMimic~\citep{liu2026tacmimic} incorporates regional contact forces into the world model and critic without requiring touch at test time. Crucially, these frameworks track reference trajectories using explicit object poses and meshes. Our Hierarchical TWM instead models contact transitions purely in non-privileged visuotactile sensor space, coupling multiscale recurrent abstraction~\citep{chung2017hmrnn} with residual feature-wise modulation~\citep{perez2018film} to guide a decoupled imitation policy over long horizons.

%% file: sections/method.tex
\section{Method}
\label{sec:method}

Long-horizon bimanual dexterous manipulation faces two coupled tensions under partial observability. First, contact events such as grasp onset, tangential slip, and release occur over single control steps, whereas the multi-stage task structure they govern spans hundreds of steps. Flat recurrent policies struggle to resolve both timescales without losing reactivity or drifting in phase. Second, tactile signals remain identically zero during free-space approach and sparse during contact, so directly concatenating raw touch with vision or backpropagating auxiliary dynamics losses into visual encoders induces causal confusion~\citep{dehaan2019causal} and destabilizes visuomotor control.

\begin{figure*}[t]
  \centering
  \includegraphics[width=\textwidth]{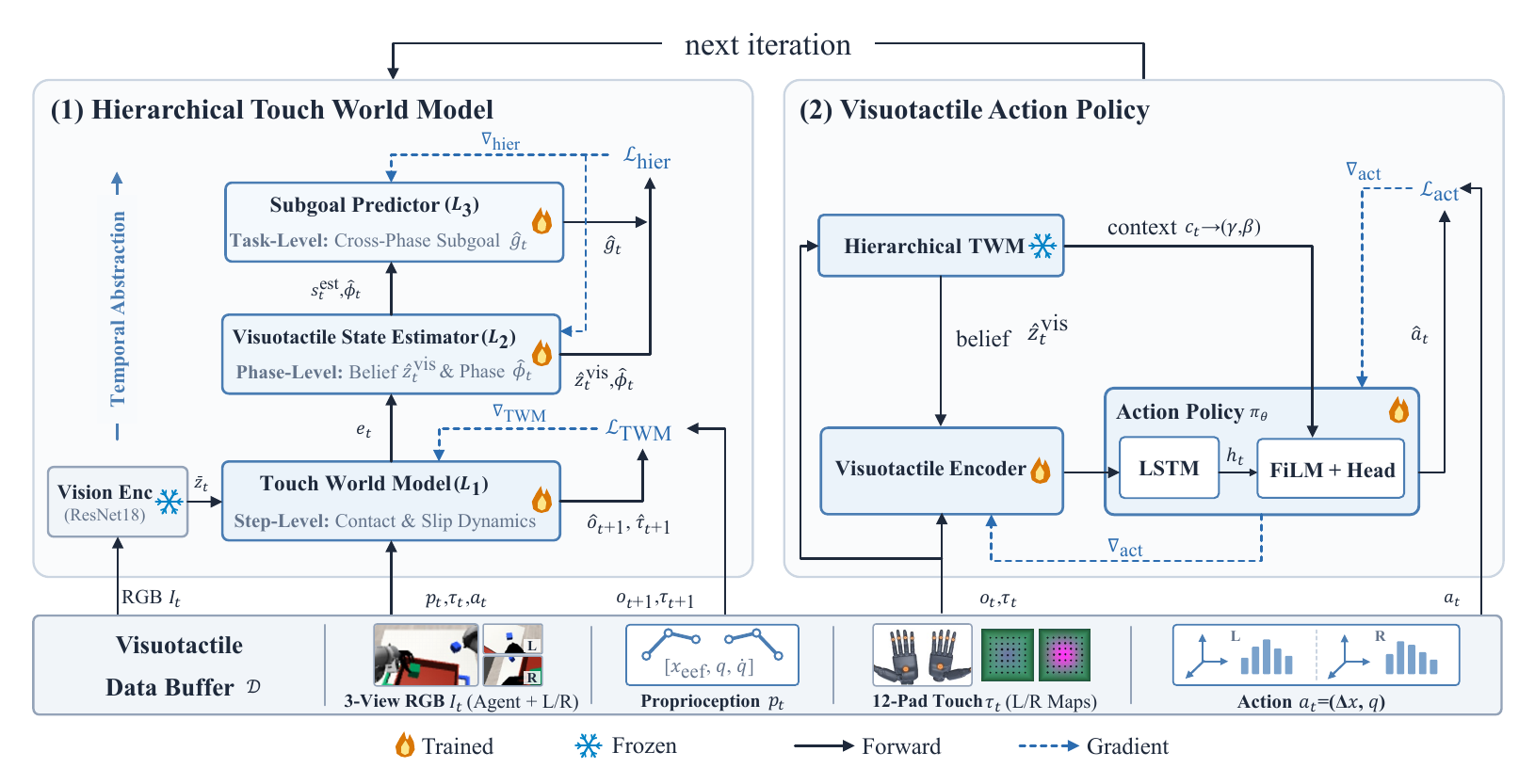}
  \vskip -0.06in
  \caption{\textbf{Overview of \ours{}.} From a visuotactile data buffer $\mathcal{D}$ storing multi-view RGB $I_t$, bimanual proprioception $p_t = [x_{\mathrm{eef}}, q, \dot{q}]$, 12-pad touch $\tau_t$, and actions $a_t = (\Delta x, q)$, training jointly optimizes two gradient-isolated branches. (1) The Hierarchical Touch World Model reads stop-gradient-isolated visual features $\bar{z}_t$ from the shared vision encoder (frozen with respect to world-model gradients) and ascends from a step-level Touch World Model ($L_1$, supervised by $\mathcal{L}_{\mathrm{TWM}}$ over next-step transitions $\hat{o}_{t+1}, \hat{\tau}_{t+1}$) to a phase-level Visuotactile State Estimator ($L_2$, predicting visual belief $\hat{z}_t^{\mathrm{vis}}$ and phase $\hat{\phi}_t$) and a task-level Subgoal Predictor ($L_3$, predicting cross-phase subgoals $\hat{g}_t$ under $\mathcal{L}_{\mathrm{hier}}$). (2) The Visuotactile Action Policy $\pi_\theta$ (two-layer LSTM with FiLM and linear head) processes live visual and gated tactile embeddings, falling back to the $L_2$ belief $\hat{z}_t^{\mathrm{vis}}$ under occlusion, while conditioned on detached context $c_t$ from the stop-gradient-isolated hierarchy. Action gradients $\nabla_{\mathrm{act}}$ update only the visuotactile encoder and $\pi_\theta$.}
  \label{fig:method}
  \vskip -0.06in
\end{figure*}

To resolve both tensions without privileged object poses or meshes, \ours{} decouples hierarchical contact world modeling from closed-loop action execution (\cref{fig:method}). Given trajectories sampled from an offline visuotactile data buffer $\mathcal{D}$, we jointly optimize two gradient-isolated components. The first is a Hierarchical Touch World Model ($L_1$ to $L_3$) that learns step-level contact and slip dynamics in sensor space and abstracts contact-grounded representations upward across progressively slower timescales. The second is a Visuotactile Action Policy ($\pi_\theta$) that fuses live observations (or reconstructed visual beliefs under occlusion) with context-gated touch and detached hierarchical context via residual feature-wise modulation.

\subsection{Problem Formulation and Visuotactile Representation}
\label{sec:method_obs}

We consider closed-loop imitation learning from a visuotactile demonstration buffer $\mathcal{D} = \{(o_t, \tau_t, a_t)_{t=1}^T\}$ without object poses, meshes, or physical parameters at inference. At step $t$, the non-tactile observation $o_t = (I_t, p_t)$ pairs $V = 3$ synchronized RGB views $I_t$ with bimanual proprioception $p_t = [x_{\mathrm{eef}}, q, \dot{q}] \in \mathbb{R}^{d_p}$ capturing end-effector poses, arm joint positions, and five-finger joint positions and velocities, while $a_t = (\Delta x, q)$ denotes the bimanual wrist-and-finger command. To represent partial visual observability, each step includes a binary camera visibility flag $v_t \in \{0, 1\}$ and a normalized occlusion age $\alpha_t \ge 0$. Independent per-view ResNet18 encoders~\citep{he2016resnet} with GroupNorm~\citep{wu2018groupnorm} and Spatial Softmax~\citep{finn2016spatial} map $I_t$ into a visual latent $z_t^{\mathrm{vis}} \in \mathbb{R}^{d_v}$.

\textbf{12-Pad Tactile Encoding.}
Rather than exposing raw mesh-level contact lists, we aggregate external contact forces across six anatomical zones per hand (palm, thumb, index, middle, ring, and pinky), yielding $P = 12$ bimanual pads while excluding intra-hand self-collisions. For each pad $p$, the total normal force $F_{n,p}$ and tangential force $F_{t,p}$ are mapped into four bounded, scale-normalized channels,
\begin{equation}
  \tau_{t,p} = \big[c_{t,p},\; \tilde{F}_{n,p},\; \tilde{F}_{t,p},\; r_{\mathrm{shear},p}\big] \in [0, 1]^4,
  \label{eq:tac_pad}
\end{equation}
where $c_{t,p} = \mathbb{I}[F_{n,p} > 10^{-4}\,\mathrm{N}]$ indicates active contact, $\tilde{F}_{\cdot,p} = \log(1 + \min(F_{\cdot,p}, F_{\max})) / \log(1 + F_{\max})$ compresses forces up to $F_{\max}$, and $r_{\mathrm{shear},p} = \min(F_{t,p}/(F_{n,p} + \epsilon_f),\, 2)/2$ captures the damped shear-to-normal ratio that rises prior to slip. Inactive pads remain identically zero. Stacking the three most recent frames forms a local tactile history $\tau_t \in \mathbb{R}^{3 \times 12 \times 4}$ that preserves force derivatives.

\textbf{Context-Gated Tactile Fusion.}
Because $\tau_t \equiv \mathbf{0}$ throughout free-space approach, naive concatenation invites overfitting to spurious visual-tactile correlations. We therefore filter touch through a context-gated encoder instantiated with separate weights for the world model ($\mathrm{Touch}_{\mathrm{wm}}$) and the action policy ($\mathrm{Touch}_{\pi}$). A shared bias-free per-pad MLP embeds $\tau_t$ into a raw tactile vector $\tilde{t}_t$, which is modulated element-wise by a soft gate conditioned on the branch context $c_t^{\mathrm{gate}} = [p_t, \operatorname{sg}(z_t^{\mathrm{ctx}}), v_t, \alpha_t]$ and the active contact fraction $\rho_t = \frac{1}{P}\sum_{p=1}^{P} c_{t,p}$,
\begin{equation}
  g_t = \sigma\!\left(\mathrm{MLP}_{\mathrm{gate}}\big([c_t^{\mathrm{gate}},\, \rho_t]\big)\right), \qquad
  t_t = g_t \odot \tilde{t}_t,
  \label{eq:touch_gate}
\end{equation}
where $\sigma(\cdot)$ is the logistic sigmoid, $\odot$ denotes element-wise multiplication, and $\operatorname{sg}(\cdot)$ is the stop-gradient operator. Initializing the final gate bias to a strongly negative value keeps $g_t \approx \mathbf{0}$ early in training, anchoring optimization on visuoproprioceptive control and admitting tactile cues selectively during contact, slip, or occlusion.

\subsection{Hierarchical Touch World Model}
\label{sec:method_pyramid}

Whereas prior differentiable world models for dexterous control rely on privileged object poses or meshes~\citep{liao2026supermimic,wang2026dexify,liu2026tacmimic}, our Hierarchical Touch World Model operates strictly in visuotactile space. To prevent auxiliary predictive objectives from perturbing visual feature extraction, the hierarchy consumes detached visual latents $\bar{z}_t$ alongside proprioception $p_t$, visibility cues $(v_t, \alpha_t)$, and gated touch $t_t^{\mathrm{wm}} = \mathrm{Touch}_{\mathrm{wm}}(\tau_t, c_t^{\mathrm{wm}})$, projected into an input token $h_t^{(0)}$.

\textbf{Continuous Temporal Abstraction.}
To connect single-step contact dynamics with hundred-step task structure without hard-coded subsampling intervals, we stack three causal GRU layers~\citep{cho2014gru} stabilized by LayerNorm~\citep{ba2016layernorm} that update at every step with progressively slower memory decay~\citep{chung2017hmrnn}. Because a GRU update gate $u_t$ interpolates between candidate and previous states via $h_t = (1 - u_t)\odot\tilde{h}_t + u_t\odot h_{t-1}$, initializing the hidden-to-hidden update-gate biases monotonically upward across $L_1$, $L_2$, and $L_3$ induces a smooth hierarchy of temporal horizons,
\begin{align}
  e_t &= \mathrm{LN}\!\left(\mathrm{GRU}_{L_1}\big(h_t^{(0)},\, h_{t-1}^{(1)}\big)\right), \label{eq:l1_gru} \\
  s_t^{\mathrm{est}} &= \mathrm{LN}\!\left(\mathrm{GRU}_{L_2}\big(e_t,\, h_{t-1}^{(2)}\big)\right). \label{eq:l2_gru}
\end{align}

\textbf{Step-Level Touch World Model ($L_1$).}
With zero initial update-gate bias, $L_1$ reacts immediately to contact onset, release, and force transients, summarizing them in the fast contact latent $e_t$. To ground $e_t$ in action-conditioned contact physics, a zero-initialized residual transition head $f_{\mathrm{TWM}}$ predicts single-step sensor transitions comprising proprioceptive displacement $\Delta\hat{p}_{t+1}$, visual-latent change $\Delta\hat{z}_{t+1}^{\mathrm{vis}}$, and next-step 12-pad tactile logits $\hat{\ell}_{t+1}^{\tau}$,
\begin{equation}
  (\Delta\hat{p}_{t+1}, \Delta\hat{z}_{t+1}^{\mathrm{vis}}, \hat{\ell}_{t+1}^{\tau})
  = f_{\mathrm{TWM}}\!\left(e_t, p_t, \operatorname{sg}(\hat{z}_t^{\mathrm{vis}}), a_t\right),
  \label{eq:dwm}
\end{equation}
producing next-step observation and tactile predictions $(\hat{o}_{t+1}, \hat{\tau}_{t+1})$. Supervising these transitions compels $e_t$ to encode how bimanual actions alter contact forces and shear before those representations ascend to slower layers.

\textbf{Phase-Level Visuotactile State Estimator ($L_2$).}
Operating at an intermediate timescale over $e_t$, $L_2$ aggregates recent contact history into $s_t^{\mathrm{est}}$ to estimate latent task state when visual feedback is degraded or ambiguous. Two compact heads decode complementary mid-scale states. First, a zero-initialized residual belief head $f_{\mathrm{occ}}$ predicts a visual-latent correction $\Delta z_t^{\mathrm{occ}} = f_{\mathrm{occ}}(s_t^{\mathrm{est}})$, yielding an occlusion-aware visual belief gated by camera visibility,
\begin{equation}
  \hat{z}_t^{\mathrm{vis}} = v_t\,\bar{z}_t + (1 - v_t)\,\big(\bar{z}_t + \Delta z_t^{\mathrm{occ}}\big).
  \label{eq:occ_belief}
\end{equation}
Under live vision ($v_t = 1$), $\hat{z}_t^{\mathrm{vis}}$ preserves $\bar{z}_t$ with zero distortion. Under visual occlusion ($v_t = 0$), it reconstructs missing visual features from proprioception and touch when occlusion augmentation is enabled during training. Second, a phase head decodes $s_t^{\mathrm{est}}$ into task-stage and contact-stability probabilities $\hat{\phi}_t = [\hat{p}_t^{\mathrm{stage}}, \hat{p}_t^{\mathrm{hold}}, \hat{p}_t^{\mathrm{slip}}]$, where $\hat{p}_t^{\mathrm{stage}} \in \Delta^3$ tracks progress across four task stages and $\hat{p}_t^{\mathrm{hold}}, \hat{p}_t^{\mathrm{slip}}$ monitor grasp retention and incipient slip.

\textbf{Task-Level Subgoal Predictor. ($L_3$).}
Using the largest positive update-gate bias to preserve intent across multi-stage milestones, $L_3$ fuses $s_t^{\mathrm{est}}$, $\hat{\phi}_t$, proprioception $p_t$, and the detached belief $\operatorname{sg}(\hat{z}_t^{\mathrm{vis}})$ through a projection layer $f_{\mathrm{proj}}$ into the apex state $s_t^{\mathrm{task}} = \mathrm{LN}(\mathrm{GRU}_{L_3}(f_{\mathrm{proj}}(\cdot), h_{t-1}^{(3)}))$. Two readout heads decode $s_t^{\mathrm{task}}$ into a compact macro latent $z_t^{\mathrm{macro}}$ and a cross-phase subgoal $\hat{g}_t = [\hat{x}_{t^+}^{\mathrm{eef}}, \hat{z}_{t^+}^{\mathrm{vis}}]$, which represents the target bimanual end-effector poses and visual latents at the next stage transition $t^+$ clamped within a bounded lookahead window.

\subsection{Visuotactile Action Policy}
\label{sec:method_exec}

Closed-loop execution (\cref{fig:method}, Panel 2) must react at every control step while exploiting the multi-scale context inferred by $L_1$ to $L_3$. We couple a Visuotactile Encoder to a single unified Action Policy $\pi_\theta$.

\textbf{Visuotactile Encoder with Belief Fallback.}
At each control step, the policy uses live visual features when cameras are unobstructed and falls back to the detached $L_2$ belief under occlusion,
\begin{equation}
  z_t^{\mathrm{vis},\pi} = v_t\,z_t^{\mathrm{vis}} + (1 - v_t)\,\operatorname{sg}(\hat{z}_t^{\mathrm{vis}}).
  \label{eq:live_vis}
\end{equation}
Concatenating $z_t^{\mathrm{vis},\pi}$, proprioception $p_t$, and policy-side gated touch $t_t^{\pi} = \mathrm{Touch}_{\pi}(\tau_t, c_t^{\pi})$ yields the fused observation token $x_t = [z_t^{\mathrm{vis},\pi}, p_t, t_t^{\pi}]$. Stopping gradients into the $L_2$ belief ensures that the visual encoders receive gradients strictly from live action supervision.

\textbf{Context-Modulated Action Policy ($\pi_\theta$).}
Within $\pi_\theta$, a two-layer LSTM~\citep{hochreiter1997lstm,mandlekar2022robomimic} updates the motor hidden state $h_t = \mathrm{LSTM}(x_t, h_{t-1})$. To supply hierarchical contact and task context without allowing motor gradients to distort world-model features, we freeze the hierarchy along the policy pathway via stop-gradient and assemble the multi-level context vector
\begin{equation}
  c_t = \operatorname{sg}\!\left(\big[e_t,\; \hat{\phi}_t,\; \hat{g}_t,\; z_t^{\mathrm{macro}}\big]\right).
  \label{eq:top_cond}
\end{equation}
A zero-initialized modulation network maps $c_t$ to scale and shift parameters $(\gamma_t, \beta_t)$ for bounded residual FiLM~\citep{perez2018film} over $h_t$, followed by a linear action readout,
\begin{equation}
\begin{aligned}
  \tilde{h}_t &= \big(1 + \lambda_{\mathrm{film}} \tanh(\gamma_t)\big) \odot h_t + \lambda_{\mathrm{film}}\,\beta_t, \\
  \hat{a}_t &= W_a \tilde{h}_t + b_a,
\end{aligned}
\label{eq:film}
\end{equation}
where $\lambda_{\mathrm{film}} > 0$ bounds the modulation amplitude. Because $(\gamma_t, \beta_t) = \mathbf{0}$ and $g_t \approx \mathbf{0}$ at initialization, $\pi_\theta$ begins at an exact visuomotor baseline ($\tilde{h}_t = h_t$) and incorporates contact dynamics, phase belief, and subgoal guidance smoothly as the world model converges.

\subsection{Decoupled Joint Optimization}
\label{sec:method_loss}

Over sequence windows of length $T$ sampled from $\mathcal{D}$, we minimize a composite objective spanning contact world modeling, hierarchical state and subgoal estimation, and closed-loop imitation,
\begin{equation}
  \mathcal{L} = \mathcal{L}_{\mathrm{TWM}} + \mathcal{L}_{\mathrm{hier}} + \mathcal{L}_{\mathrm{act}}.
  \label{eq:loss_total}
\end{equation}
Future and unoccluded target frames share the spatial crop offset of input frames and are encoded without gradients.

\textbf{Touch World Model Objective ($\mathcal{L}_{\mathrm{TWM}}$).}
We supervise $L_1$ using Smooth-$L_1$ loss $\ell_{\mathrm{sm}}$ on proprioceptive and detached visual-latent transitions together with a contact-masked tactile transition loss $\mathcal{L}_{\mathrm{tac}}$,
\begin{equation}
\begin{aligned}
  \mathcal{L}_{\mathrm{TWM}} =\;& \lambda_{\mathrm{dyn}}\Big[\ell_{\mathrm{sm}}\big(\Delta\hat{p}_{t+1}, p_{t+1} - p_t\big) \\
  &+ \ell_{\mathrm{sm}}\big(\Delta\hat{z}_{t+1}^{\mathrm{vis}}, \operatorname{sg}(z_{t+1}^{\mathrm{vis}}) - \operatorname{sg}(z_t^{\mathrm{vis}})\big)\Big] \\
  &+ \lambda_{\mathrm{tac}}\,\mathcal{L}_{\mathrm{tac}}.
\end{aligned}
\label{eq:loss_dwm}
\end{equation}
Because most pads are inactive at any instant, uniform force regression biases predictions toward zero. We therefore split $\mathcal{L}_{\mathrm{tac}}$ into binary cross-entropy over contact presence across all $P$ pads plus Smooth-$L_1$ regression on predicted force and shear channels $\sigma(\hat{\ell}_{t+1,p,k}^{\tau})$ ($k \in \{1, 2, 3\}$) masked strictly to active contacts,
\begin{equation}
\begin{aligned}
  \mathcal{L}_{\mathrm{tac}} =\;& \frac{1}{P}\sum_{p=1}^{P}\mathrm{BCE}\big(\hat{\ell}_{t+1,p,0}^{\tau}, c_{t+1,p}\big) \\
  &+ \frac{\sum_{p=1}^{P} c_{t+1,p}\,\bar{\ell}_{p}}{\max\!\left(\sum_{p=1}^{P} c_{t+1,p},\, 1\right)},
\end{aligned}
\label{eq:loss_tac}
\end{equation}
where $\bar{\ell}_{p} = \frac{1}{3}\sum_{k=1}^{3} \ell_{\mathrm{sm}}(\sigma(\hat{\ell}_{t+1,p,k}^{\tau}),\, \tau_{t+1,p,k})$. Vision-only ablations omit $\mathrm{Touch}_{\mathrm{wm}}$, $\mathrm{Touch}_{\pi}$, and $\mathcal{L}_{\mathrm{tac}}$.

\textbf{Hierarchical State and Subgoal Objective ($\mathcal{L}_{\mathrm{hier}}$).}
The upper levels $L_2$ and $L_3$ are trained via
\begin{equation}
\begin{aligned}
  \mathcal{L}_{\mathrm{hier}} =\;& \lambda_{\mathrm{occ}}\,\mathcal{L}_{\mathrm{occ}}
  + \lambda_{\mathrm{stage}}\,\mathcal{L}_{\mathrm{stage}}
  + \lambda_{\mathrm{hold}}\,\mathcal{L}_{\mathrm{hold}} \\
  &+ \lambda_{\mathrm{slip}}\,\mathcal{L}_{\mathrm{slip}}
  + \lambda_{\mathrm{sg}}\,\mathcal{L}_{\mathrm{subgoal}},
\end{aligned}
\label{eq:loss_hier}
\end{equation}
where $\mathcal{L}_{\mathrm{occ}}$ applies Smooth-$L_1$ between $\hat{z}_t^{\mathrm{vis}}$ and detached clean visual latents $\operatorname{sg}(z_t^{\mathrm{clean}})$ on synthetically occluded steps ($v_t = 0$). Phase supervision combines four-class cross-entropy $\mathcal{L}_{\mathrm{stage}}$, binary cross-entropy $\mathcal{L}_{\mathrm{hold}}$, and positive-weighted binary cross-entropy $\mathcal{L}_{\mathrm{slip}}$ to counter sparse slip events, while $\mathcal{L}_{\mathrm{subgoal}}$ applies Smooth-$L_1$ to future end-effector poses across all $T$ steps and to the lookahead visual latent at $t = T$.

\textbf{Action Objective ($\mathcal{L}_{\mathrm{act}}$) and Gradient Isolation.}
Finally, $\mathcal{L}_{\mathrm{act}} = \frac{1}{T}\sum_{t=1}^{T}\|\hat{a}_t - a_t\|_2^2$ supervises closed-loop bimanual actions. Bidirectional stop-gradient boundaries partition the backward pass into non-interfering gradient flows (\cref{fig:method}). Specifically, $\nabla_{\mathrm{TWM}}$ and $\nabla_{\mathrm{hier}}$ train the Hierarchical TWM without perturbing the visual encoders, while $\nabla_{\mathrm{act}}$ updates the visuotactile encoder and $\pi_\theta$ without distorting contact dynamics. Architectural dimensions, initialization values, and loss weights are detailed in \cref{sec:exp_setup}.

%% file: sections/experiments.tex
\section{Experiments}
\label{sec:exp}

\begin{table*}[t!]
\centering
\caption{\textbf{Success rates across six DexMimicGen tasks}, evaluated under standard training at $p_{\mathrm{occ}} = 0$ over 50 held-out episodes. Each cell reports success rates in percent ordered as BC-RNN / \ours{}-V / \ours{}. Friction Shift scales contact friction to $0.55\times$, Visual Occlusion injects three 50-step camera blackouts, and Perturbed averages both disturbed settings. Bold marks the best method per task and setting, and gains are computed from unrounded six-task averages.}
\label{tab:main_results}
\vspace{1mm}
\begingroup
\small
\setlength{\tabcolsep}{7pt}
\renewcommand{\arraystretch}{0.94}
\setlength{\aboverulesep}{0.28ex}
\setlength{\belowrulesep}{0.28ex}
\begin{tabular}{lccccc}
\toprule
\textbf{Task} & \textbf{Nominal} & \textbf{Friction Shift} & \textbf{Visual Occlusion} & \textbf{Perturbed} & \textbf{Overall} \\
\cmidrule(lr){2-6}
 & \multicolumn{5}{c}{\footnotesize Success rate (\%) ordered as BC-RNN \,/\, \ours{}-V \,/\, \textbf{\ours{}}} \\
\midrule
LiftTray      & 74\,/\,80\,/\,\textbf{82}   & 52\,/\,74\,/\,\textbf{90}   & 12\,/\,12\,/\,\textbf{16}   & 32\,/\,43\,/\,\textbf{53}   & 46.0\,/\,55.3\,/\,\textbf{62.7} \\
BoxCleanup    & 72\,/\,64\,/\,\textbf{74}   & 52\,/\,52\,/\,\textbf{58}   & 10\,/\,\textbf{12}\,/\,10   & 31\,/\,32\,/\,\textbf{34}   & 44.7\,/\,42.7\,/\,\textbf{47.3} \\
DrawerCleanup & 84\,/\,\textbf{96}\,/\,86   & 64\,/\,\textbf{70}\,/\,58   & 12\,/\,10\,/\,\textbf{18}   & 38\,/\,\textbf{40}\,/\,38   & 53.3\,/\,\textbf{58.7}\,/\,54.0 \\
CanSortRandom & \textbf{100}\,/\,88\,/\,90  & \textbf{98}\,/\,90\,/\,94   & \textbf{64}\,/\,50\,/\,58   & \textbf{81}\,/\,70\,/\,76   & \textbf{87.3}\,/\,76.0\,/\,80.7 \\
Pouring       & 54\,/\,\textbf{66}\,/\,62   & 68\,/\,\textbf{76}\,/\,70   & 22\,/\,26\,/\,\textbf{28}   & 45\,/\,\textbf{51}\,/\,49   & 48.0\,/\,\textbf{56.0}\,/\,53.3 \\
Coffee        & \textbf{42}\,/\,\textbf{42}\,/\,40 & 46\,/\,\textbf{52}\,/\,36 & 8\,/\,6\,/\,\textbf{20}   & 27\,/\,\textbf{29}\,/\,28   & 32.0\,/\,\textbf{33.3}\,/\,32.0 \\
\midrule
\rowcolor{rowgray}
\textbf{Mean} & 71.0\,/\,\textbf{72.7}\,/\,72.3 & 63.3\,/\,\textbf{69.0}\,/\,67.7 & 21.3\,/\,19.3\,/\,\textbf{25.0} & 42.3\,/\,44.2\,/\,\textbf{46.3} & 51.9\,/\,53.7\,/\,\textbf{55.0} \\
\bottomrule
\end{tabular}
\endgroup
\vspace{-2mm}
\end{table*}

\subsection{Experimental Setup}
\label{sec:exp_setup}

\textbf{Tasks and Evaluation Settings.}
We evaluate on all six five-fingered bimanual tasks in DexMimicGen~\citep{jiang2025dexmimicgen}, namely TwoArmLiftTray, TwoArmBoxCleanup, TwoArmDrawerCleanup, TwoArmCanSortRandom, TwoArmPouring, and TwoArmCoffee, omitting the TwoArm prefix hereafter for brevity. All policies receive three synchronized RGB views and bimanual proprioception without object poses or meshes, while \ours{} adds the 12-pad tactile history $\tau_t \in \mathbb{R}^{3\times 12\times 4}$. Each policy is evaluated over 50 held-out episodes per task from identical initial states under a fixed training seed across three settings. Nominal uses clean frames and default physics, Friction Shift scales contact friction to $0.55\times$ to induce slip, and Visual Occlusion freezes all camera views across three 50-step windows at steps 45 to 95, 135 to 185, and 225 to 275 with $\pm 2$-pixel jitter. Main models train at $p_{\mathrm{occ}} = 0$ under default physics to evaluate unseen perturbations, while an occlusion-augmented suite trains all models at $p_{\mathrm{occ}} = 0.15$ to activate $f_{\mathrm{occ}}$ and $\mathcal{L}_{\mathrm{occ}}$.

\begin{table*}[t!]
\centering
\caption{\textbf{Occlusion-augmented training at $p_{\mathrm{occ}} = 0.15$ across six DexMimicGen tasks}, evaluated over 50 held-out episodes per cell while omitting the TwoArm prefix. Each cell reports success rates in percent ordered as BC-RNN / \ours{}-V / \ours{}. Bold marks the best method per task and setting.}
\label{tab:occ_aug}
\vspace{1mm}
\begingroup
\small
\setlength{\tabcolsep}{7pt}
\renewcommand{\arraystretch}{0.94}
\setlength{\aboverulesep}{0.28ex}
\setlength{\belowrulesep}{0.28ex}
\begin{tabular}{lccccc}
\toprule
\textbf{Task} & \textbf{Nominal} & \textbf{Friction Shift} & \textbf{Visual Occlusion} & \textbf{Perturbed} & \textbf{Overall} \\
\cmidrule(lr){2-6}
 & \multicolumn{5}{c}{\footnotesize Success rate (\%) ordered as BC-RNN \,/\, \ours{}-V \,/\, \textbf{\ours{}}} \\
\midrule
LiftTray      & 78\,/\,\textbf{80}\,/\,62   & 80\,/\,\textbf{90}\,/\,80   & 42\,/\,48\,/\,\textbf{60}   & 61\,/\,69\,/\,\textbf{70}   & 66.7\,/\,\textbf{72.7}\,/\,67.3 \\
BoxCleanup    & 62\,/\,\textbf{76}\,/\,74   & 60\,/\,72\,/\,\textbf{74}   & 24\,/\,\textbf{40}\,/\,14   & 42\,/\,\textbf{56}\,/\,44   & 48.7\,/\,\textbf{62.7}\,/\,54.0 \\
DrawerCleanup & 92\,/\,\textbf{98}\,/\,92   & 70\,/\,\textbf{82}\,/\,74   & 80\,/\,70\,/\,\textbf{84}   & 75\,/\,76\,/\,\textbf{79}   & 80.7\,/\,\textbf{83.3}\,/\,\textbf{83.3} \\
CanSortRandom & 92\,/\,80\,/\,\textbf{100}  & 92\,/\,84\,/\,\textbf{100}  & 78\,/\,76\,/\,\textbf{86}   & 85\,/\,80\,/\,\textbf{93}   & 87.3\,/\,80.0\,/\,\textbf{95.3} \\
Pouring       & 32\,/\,\textbf{54}\,/\,\textbf{54} & 58\,/\,\textbf{64}\,/\,60 & 12\,/\,40\,/\,\textbf{52} & 35\,/\,52\,/\,\textbf{56} & 34.0\,/\,52.7\,/\,\textbf{55.3} \\
Coffee        & \textbf{36}\,/\,34\,/\,34   & \textbf{60}\,/\,54\,/\,54   & \textbf{26}\,/\,16\,/\,10   & \textbf{43}\,/\,35\,/\,32   & \textbf{40.7}\,/\,34.7\,/\,32.7 \\
\midrule
\rowcolor{rowgray}
\textbf{Mean} & 65.3\,/\,\textbf{70.3}\,/\,69.3 & 70.0\,/\,\textbf{74.3}\,/\,73.7 & 43.7\,/\,48.3\,/\,\textbf{51.0} & 56.8\,/\,61.3\,/\,\textbf{62.3} & 59.7\,/\,64.3\,/\,\textbf{64.7} \\
\bottomrule
\end{tabular}
\endgroup
\vspace{-2mm}
\end{table*}

\textbf{Baselines and Implementation Details.}
We compare \ours{} against BC-RNN~\citep{mandlekar2022robomimic,jiang2025dexmimicgen}, and the vision-only ablation \ours{}-V, which keeps the $L_1$ to $L_3$ hierarchy, stop-gradient boundaries, and FiLM modulation in $\pi_\theta$ without touch encoders or $\mathcal{L}_{\mathrm{tac}}$. All models share identical splits, per-view $76\times 76$ crops yielding $d_v = 192$, a two-layer LSTM, and 300k-step AdamW training with batch size $16$, sequence length $T = 10$, weight decay $10^{-4}$, and a learning rate cosine-decayed from $10^{-4}$ to $10^{-5}$. For \ours{}, forces saturate at $F_{\max} = 50\,\mathrm{N}$ with $\epsilon_f = 0.5\,\mathrm{N}$, touch encoders output 144-D features with gate bias $-4.0$, and $L_1$ to $L_3$ use 256-unit GRUs with update-gate biases $0.0$, $+0.5$, and $+1.0$, a 64-D macro latent, lookahead $t^+ \in [t+8, t+30]$, and $\lambda_{\mathrm{film}} = 0.25$. Training uses tactile dropout $0.10$, feature dropout $0.15$, positive slip weight $5.0$, and loss weights $\lambda_{\mathrm{dyn}} = 0.25$, $\lambda_{\mathrm{tac}} = 0.20$, $\lambda_{\mathrm{occ}} = 0.80$, $\lambda_{\mathrm{stage}} = 0.25$, $\lambda_{\mathrm{hold}} = 0.15$, $\lambda_{\mathrm{slip}} = 0.15$, and $\lambda_{\mathrm{sg}} = 0.35$.

\subsection{Quantitative Results}
\label{sec:exp_main}

\textbf{Performance on DexMimicGen.}
\cref{tab:main_results} reports closed-loop success rates across all six tasks under standard training at $p_{\mathrm{occ}} = 0$. Overall, \ours{} achieves the highest mean success at $55.0\%$, outperforming \ours{}-V at $53.7\%$ and BC-RNN at $51.9\%$ for a $6\%$ relative gain over the flat baseline. Under Nominal execution, \ours{} attains $72.3\%$, surpassing BC-RNN at $71.0\%$ and matching \ours{}-V at $72.7\%$ while leading contact-heavy assembly tasks such as LiftTray and BoxCleanup. Even on CanSortRandom, where unobstructed color cues allow flat BC-RNN to reach $100\%$, adding touch improves the hierarchical policy from $88\%$ to $90\%$. This confirms that near-closed context gating, bidirectional gradient isolation, and identity-initialized FiLM incorporate distributed touch without disrupting clean visuomotor control.

The value of contact dynamics becomes clearest once physical or visual assumptions break, lifting \ours{} to the highest Perturbed mean at $46.3\%$ compared with $44.2\%$ for \ours{}-V and $42.3\%$ for BC-RNN. Across tasks, the performance distribution follows a clear physical pattern, with gains concentrating where contact state is either unobservable from pixels or changes faster than visible object motion. Under Visual Occlusion, \ours{} improves mean success to $25.0\%$, outperforming \ours{}-V by $+5.7\,$pp and BC-RNN by $+3.7\,$pp while beating \ours{}-V on five of six tasks. Under Friction Shift, both hierarchical policies exceed flat BC-RNN by more than $4\,$pp, and on LiftTray, where incipient slip during bimanual handle lifting causes frequent drops, immediate shear and normal feedback drives \ours{} to $90\%$, ahead of BC-RNN by $+38\,$pp and \ours{}-V by $+16\,$pp. Coffee illustrates this modality trade-off directly. Under live-vision Friction Shift, lightweight pod alignment produces sparse fingertip forces while unobstructed cameras already expose misalignment, letting vision-only \ours{}-V lead at $52\%$ versus $36\%$. Once cameras freeze on the exact same task, the bottleneck shifts to contact sensing and \ours{} reverses the margin to $20\%$ versus $6\%$.

\begin{table}[t!]
\centering
\caption{\textbf{Closed-loop process diagnostics under Visual Occlusion} across all six tasks, averaged over 300 held-out episodes per method in percent. Bold marks the best result.}
\label{tab:process_mechanics}
\vspace{1mm}
\begingroup
\footnotesize
\setlength{\tabcolsep}{4.5pt}
\renewcommand{\arraystretch}{0.96}
\setlength{\aboverulesep}{0.28ex}
\setlength{\belowrulesep}{0.28ex}
\begin{tabular}{@{}clccc@{}}
\toprule
\textbf{$p_{\mathrm{occ}}$} & \textbf{Method} & \textbf{Slip Rec.} & \textbf{$L_2$ Stage} & \textbf{Late $S_3$} \\
\midrule
\multirow{3}{*}{$0$}
  & BC-RNN            & 72.8 & --   & 47.3 \\
  & \ours{}-V         & 67.9 & 65.1 & 45.7 \\
  & \textbf{\ours{}}  & \textbf{75.3} & \textbf{67.5} & \textbf{48.3} \\
\midrule
\multirow{3}{*}{$0.15$}
  & BC-RNN            & 88.0 & --   & 70.0 \\
  & \ours{}-V         & 87.8 & 75.3 & 68.7 \\
  & \textbf{\ours{}}  & \textbf{92.1} & \textbf{80.5} & \textbf{77.0} \\
\bottomrule
\end{tabular}
\endgroup
\vspace{-2mm}
\end{table}

\textbf{Effect of Occlusion Augmentation.}
Training with synthetic blackout augmentation at $p_{\mathrm{occ}} = 0.15$ activates the $L_2$ belief head $f_{\mathrm{occ}}$ and $\mathcal{L}_{\mathrm{occ}}$, substantially improving occlusion resilience across all models in \cref{tab:occ_aug}. For \ours{}, Visual Occlusion success more than doubles from $25.0\%$ to $51.0\%$, raising Perturbed mean to $62.3\%$ and Overall mean to $64.7\%$, an $8.4\%$ relative gain over BC-RNN at $59.7\%$. Importantly, synthetic occlusion training does not render touch redundant. Rather than allowing proprioception alone to bridge camera freezes, active belief reconstruction preserves and widens the lead of \ours{} under Visual Occlusion at $51.0\%$ compared with $48.3\%$ for \ours{}-V and $43.7\%$ for BC-RNN. The largest gains appear on tasks requiring sustained multi-contact coordination across occlusions, including Pouring at $52\%$ versus $40\%$ and $12\%$, LiftTray at $60\%$ versus $48\%$ and $42\%$, DrawerCleanup at $84\%$, and CanSortRandom, where \ours{} reaches $100\%$ under both Nominal and Friction Shift and $95.3\%$ overall. Comparing \cref{tab:main_results} and \cref{tab:occ_aug} also reveals two clear trends. First, training against visual dropout acts as a cross-modal regularizer that strengthens Friction Shift performance across all three methods, lifting \ours{} from $67.7\%$ to $73.7\%$, while trading off a modest $2$ to $6\,$pp reduction in Nominal accuracy. Second, on tasks with brief or low-force contact such as Coffee and BoxCleanup, occlusion augmentation benefits vision-only baselines more strongly under blackout, indicating that tactile-driven belief reconstruction is most effective when continuous multi-finger contact anchors the latent state.

\begin{table}[t!]
\centering
\caption{\textbf{Inference-time tactile negative controls on \ours{}}, reported as success rate in percent over 50 episodes per cell. Zeroing touch or cyclically permuting fingertip pads degrades mean success across all three settings.}
\label{tab:negctrl}
\vspace{1mm}
\begingroup
\scriptsize
\setlength{\tabcolsep}{2.6pt}
\renewcommand{\arraystretch}{0.92}
\setlength{\aboverulesep}{0.25ex}
\setlength{\belowrulesep}{0.25ex}
\resizebox{\linewidth}{!}{%
\begin{tabular}{lccccccccc}
\toprule
\multirow{2}{*}{\textbf{Task}} & \multicolumn{3}{c}{\textbf{Nominal}} & \multicolumn{3}{c}{\textbf{Friction Shift}} & \multicolumn{3}{c}{\textbf{Visual Occ.}} \\
\cmidrule(lr){2-4}\cmidrule(lr){5-7}\cmidrule(lr){8-10}
 & Live & Zero & Perm. & Live & Zero & Perm. & Live & Zero & Perm. \\
\midrule
LiftTray      & \textbf{82} & 80 & 80 & 90 & \textbf{92} & 90 & \textbf{16} & 8 & 10 \\
BoxCleanup    & 74 & 74 & \textbf{76} & 58 & 42 & \textbf{62} & 10 & \textbf{24} & 14 \\
DrawerCleanup & 86 & \textbf{88} & 86 & 58 & 62 & \textbf{70} & 18 & \textbf{20} & 16 \\
CanSortRandom & \textbf{90} & 88 & 88 & \textbf{94} & 90 & 88 & \textbf{58} & 54 & 46 \\
Pouring       & \textbf{62} & \textbf{62} & \textbf{62} & \textbf{70} & \textbf{70} & 66 & \textbf{28} & 24 & 14 \\
Coffee        & \textbf{40} & 28 & 24 & \textbf{36} & 24 & 18 & \textbf{20} & 14 & 14 \\
\midrule
\rowcolor{rowgray}
\textbf{Mean} & \textbf{72.3} & 70.0 & 69.3 & \textbf{67.7} & 63.3 & 65.7 & \textbf{25.0} & 24.0 & 19.0 \\
\bottomrule
\end{tabular}}
\endgroup
\vspace{-2mm}
\end{table}

\begin{table*}[t!]
\centering
\caption{\textbf{Paired rollout comparison from identical initial states} under Visual Occlusion on DrawerCleanup from an initial error of $53.1\,$cm and under Friction Shift on LiftTray from an initial error of $42.2\,$cm. Error measures ground-truth Euclidean goal distance from MuJoCo kinematics, and Stage records the highest task milestone reached.}
\label{tab:mechanistic}
\vspace{1mm}
\begingroup
\footnotesize
\setlength{\tabcolsep}{4.5pt}
\renewcommand{\arraystretch}{0.92}
\setlength{\aboverulesep}{0.25ex}
\setlength{\belowrulesep}{0.25ex}
\resizebox{\textwidth}{!}{%
\begin{tabular}{llccccl}
\toprule
\textbf{Task and Setting} & \textbf{Method} & \textbf{Error (cm $\downarrow$)} & \textbf{Red. (\% $\uparrow$)} & \textbf{Stage} & \textbf{Outcome (Steps)} & \textbf{Execution Behavior} \\
\midrule
\multirow{3}{*}{\shortstack[l]{DrawerCleanup\\Visual Occlusion}}
  & BC-RNN              & 52.6 &  0.9 & 0 / 3 & Fail (550)           & Stalls before grasp and closes empty drawer \\
  & \ours{}-V           & 43.4 & 18.3 & 1 / 3 & Fail (550)           & Drops mug during occlusion and misses insertion \\
  & \textbf{\ours{}}    & \textbf{10.7} & \textbf{79.8} & \textbf{3 / 3} & \textbf{Success (502)} & \textbf{Holds mug across occlusions and inserts it} \\
\midrule
\multirow{3}{*}{\shortstack[l]{LiftTray\\Friction Shift}}
  & BC-RNN              & 27.2 & 35.5 & 2 / 3 & Fail (750)           & Misses second block and lifts half-empty tray \\
  & \ours{}-V           & 35.6 & 15.6 & 2 / 3 & Fail (750)           & Loses grip under slip and drops block from tray \\
  & \textbf{\ours{}}    & \textbf{6.1}  & \textbf{85.5} & \textbf{3 / 3} & \textbf{Success (561)} & \textbf{Places both blocks and lifts tray evenly} \\
\bottomrule
\end{tabular}}
\endgroup
\vspace{-2mm}
\end{table*}

\subsection{Mechanistic Diagnostics and Ablations}
\label{sec:exp_ablation}

\textbf{Process Diagnostics Across 300 Episodes.}
To explain how distributed touch reshapes long-horizon execution beyond final success rates, \cref{tab:process_mechanics} aggregates three closed-loop metrics under Visual Occlusion across all 300 held-out episodes per method, namely slip recovery after contact slip, $L_2$ stage-tracking accuracy against ground-truth simulator stages, and late-stage $S_3$ progression. Two clear mechanisms emerge. First, an ungrounded vision-only hierarchy drifts under occlusion. At both $p_{\mathrm{occ}} = 0$ and $p_{\mathrm{occ}} = 0.15$, \ours{}-V falls behind flat BC-RNN in slip recovery and late-stage $S_3$ progression because slower layers extrapolate stage beliefs solely from proprioceptive momentum after an unseen drop. Grounding $L_1$ in 12-pad contact forces reverses this failure, raising slip recovery over \ours{}-V by $+7.4\,$pp at $p_{\mathrm{occ}} = 0$ and $+4.3\,$pp at $p_{\mathrm{occ}} = 0.15$. Across Friction Shift episodes at $p_{\mathrm{occ}} = 0$, \ours{} likewise leads slip recovery at $90.4\%$ compared with $90.3\%$ for \ours{}-V and $89.9\%$ for BC-RNN. Second, touch and visual-belief reconstruction reinforce one another rather than acting redundantly. Activating $f_{\mathrm{occ}}$ at $p_{\mathrm{occ}} = 0.15$ widens the margin of \ours{} over \ours{}-V from $+2.4\,$pp to $+5.2\,$pp in $L_2$ stage accuracy, leading on five of six tasks, and from $+2.6\,$pp to $+8.3\,$pp in late-stage progression. Whereas proprioception reports only finger motion, touch verifies physical object coupling and turns $f_{\mathrm{occ}}$ into a contact-grounded belief filter. Across successful Friction Shift episodes, average rollout lengths remain nearly identical at $339.8$ steps for \ours{} versus $334.4$ steps for \ours{}-V, confirming that \ours{} gains robustness by stabilizing slips promptly so harder episodes survive rather than rushing execution.

\begin{figure*}[tp]
  \centering
  \includegraphics[width=0.92\textwidth,height=0.80\textheight,keepaspectratio]{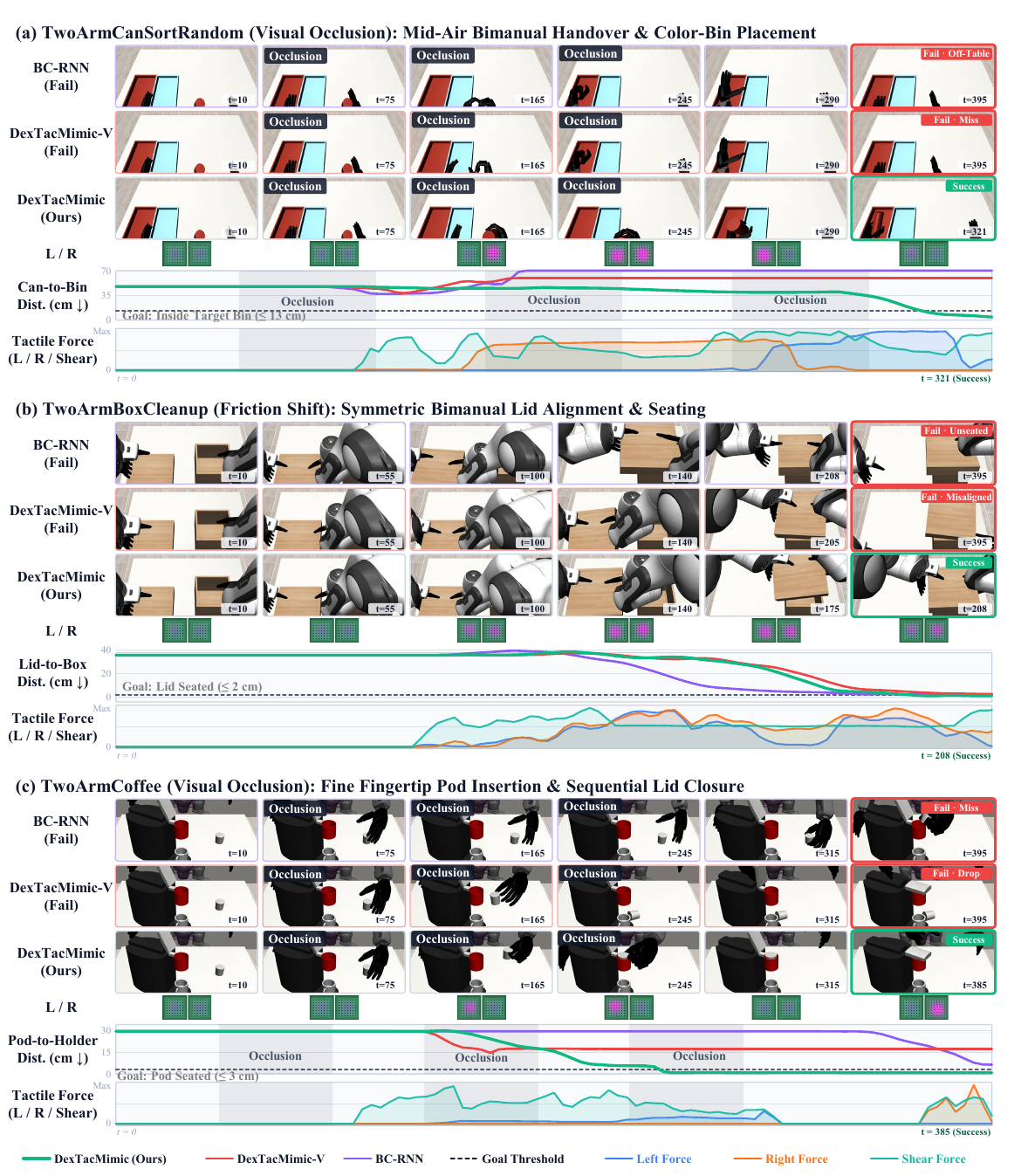}
  \vskip -0.05in
  \caption{\textbf{Paired qualitative case studies across three additional tasks} from identical initial states, complementing \cref{fig:teaser} and \cref{tab:mechanistic}. Each panel aligns keyframes of BC-RNN, \ours{}-V, and \ours{} with left and right tactile maps, MuJoCo goal distance, and normalized tactile forces of \ours{} over $t \in [0, T_{\mathrm{ours}}]$. On CanSortRandom under Visual Occlusion in panel a, \ours{} completes a mid-air handover during the third occlusion window at $t = 245$ and places the can at $t = 321$. On BoxCleanup under Friction Shift in panel b, bilateral contact stabilizes and seats the lid at $t = 208$ while both baselines stall. On Coffee under Visual Occlusion in panel c, fingertip touch guides pod insertion before right-hand lid closure during $t \in [355, 385]$.}
  \label{fig:case_studies}
\end{figure*}

\textbf{Tactile Negative Controls.}
To confirm that these improvements rely causally on physically aligned touch rather than model capacity, we evaluate the standard \ours{} models under two inference-time perturbations from identical initial states. Zero Touch clamps $\tau_t \equiv \mathbf{0}$ throughout the rollout, and Finger Permutation cyclically permutes the five fingertip pads on each hand while preserving total force magnitude. As shown in \cref{tab:negctrl}, both controls degrade six-task mean success in every setting. Zeroing touch drops Nominal success by $2.3\,$pp and Friction Shift success by $4.3\,$pp back to the BC-RNN baseline of $63.3\%$, with steep drops on BoxCleanup and Coffee. Under Visual Occlusion, zeroing touch hurts four of six tasks and halves LiftTray success, although a single outlier on BoxCleanup moderates the mean drop to $1.0\,$pp. Notably, cyclic finger permutation causes an even steeper occlusion drop of $6.0\,$pp across five of six tasks, including losses of $14\,$pp on Pouring and $12\,$pp on CanSortRandom. Because permutation preserves aggregate contact force while scrambling anatomical finger identity, this degradation confirms that the $L_1$ TWM and $L_2$ estimator rely on structured per-finger contact geometry, such as thumb-finger opposition during slip or handoff, rather than a coarse binary contact cue.

\subsection{Qualitative Analysis}
\label{sec:exp_qual}

To inspect how tactile feedback guides closed-loop execution step by step, we compare paired rollouts from identical initial states across five tasks in \cref{fig:teaser}, \cref{tab:mechanistic}, and \cref{fig:case_studies}.

\textbf{Fast Grasp Stabilization Under Friction Shift.}
When friction drops to $0.55\times$, incipient slip produces minimal immediate pixel displacement. On BoxCleanup in \cref{fig:case_studies}b, shear force rises immediately upon lid contact at step 73 alongside symmetric left and right normal force envelopes. Guided by this bilateral feedback, \ours{} stabilizes the grasp, resists rotational skew, and seats the lid below the $2\,$cm threshold in 208 steps at $1.0\,$cm error and $99.5\%$ $L_2$ stage accuracy. Both BC-RNN and \ours{}-V miss the early slip and stall misaligned across all 400 steps at $2.2\,$cm and $3.1\,$cm error. Similarly, on LiftTray in \cref{fig:teaser} and \cref{tab:mechanistic}, \ours{} reacts to rising shear by clamping both blocks securely before initiating a balanced lift, finishing in 561 steps at $6.1\,$cm error and $99.3\%$ stage accuracy. Both vision-only baselines fail across the full 750-step horizon, as BC-RNN lifts a half-empty tray and \ours{}-V advances its stage belief prematurely at $46.0\%$ stage accuracy while dropping a block during handle alignment.

\textbf{Continuous Contact Tracking Across Visual Occlusion.}
During 50-step camera occlusions, vision-only policies quickly lose phase alignment. On DrawerCleanup in \cref{fig:teaser} and \cref{tab:mechanistic}, BC-RNN stalls before grasping and closes an empty drawer at $52.6\,$cm error, while \ours{}-V drops the mug mid-occlusion at $29.8\%$ stage accuracy. By contrast, \ours{} sustains active contact across $87.1\%$ of the episode and $87.3\%$ inside occlusion windows, keeping $100.0\%$ $L_2$ stage accuracy throughout occlusions and closing the drawer at step 502. On CanSortRandom in \cref{fig:case_studies}a, sustained right-hand contact from step 92 transfers smoothly to left-hand support at step 218 inside the third occlusion window, visible as an overlapping handoff from orange right force to blue left force. This continuous tactile handoff completes placement at step 321 with $4.1\,$cm error and $99.7\%$ stage accuracy, whereas \ours{}-V misses at $59.5\,$cm and BC-RNN knocks the can off the table. On Coffee in \cref{fig:case_studies}c, fingertip normal and shear cues guide blind pod seating from $29.3\,$cm to $0.8\,$cm across occlusions and trigger a clean right-hand lid-closure pulse between steps 355 and 385. In contrast, \ours{}-V drops the pod at $43.2\%$ stage accuracy and BC-RNN misses the holder. Across all three trajectories in \cref{fig:case_studies}, every tactile channel remains identically zero during free-space approach prior to first contact at steps 92, 73, and 108, directly demonstrating why the near-closed context-gated encoder preserves clean visuomotor behavior in free space before engaging selectively at contact onset.

%% file: sections/conclusion.tex
\section{Conclusion}
\label{sec:conclusion}

We introduced \ours{}, a visuotactile framework for long-horizon bimanual dexterous manipulation that decouples hierarchical contact world modeling from closed-loop action execution. Operating purely in sensor space without privileged object poses, the three-level Hierarchical Touch World Model learns step-level contact and slip dynamics at the palms and fingertips and abstracts them continuously into occlusion-aware visual beliefs, phase and stability estimates, and cross-phase subgoals. Isolated by bidirectional stop-gradient boundaries, the unified Visuotactile Action Policy fuses live observations or reconstructed beliefs with context-gated touch and detached hierarchical context through zero-initialized residual modulation. Across six multi-stage DexMimicGen tasks under nominal execution, friction shift, and visual occlusion, \ours{} achieves a zero-shot overall success rate of 55.0\% compared with 51.9\% for BC-RNN and 53.7\% for \ours{}-V, while occlusion-augmented training raises occlusion success to 51.0\% and overall success to 64.7\%. Tactile negative controls and paired qualitative rollout analyses confirm that immediate fingertip and palm feedback enables faster grasp stabilization under slip, sustains contact across prolonged blackouts, and prevents blind stage progression.